\documentclass[letterpaper]{article}
\usepackage[preprint]{aaai2027}
\usepackage[hyphens]{url}
\usepackage{graphicx}
\usepackage{natbib}
\usepackage{caption}
\usepackage{booktabs}

\title{Benchmarking Corruption Robustness for\\
Feed-Forward 3D Reconstruction Models}
\author{
    Zhiheng Zhang\textsuperscript{\rm 1}, Dongliang Xu\textsuperscript{\rm 1}\corresponding, Xiangtao Kong\textsuperscript{\rm 2},
    Shengliang Liu\textsuperscript{\rm 1}, Tianyu Wang\textsuperscript{\rm 3}, Yue Yao\textsuperscript{\rm 1}
}
\affiliations{
    \textsuperscript{\rm 1}Shandong University\\
    \textsuperscript{\rm 2}The Hong Kong Polytechnic University\\
    \textsuperscript{\rm 3}Mohamed bin Zayed University of Artificial Intelligence\\
    zhiheng.zhang@mail.sdu.edu.cn, xudongliang@sdu.edu.cn, yaoyorke@gmail.com
}

\begin{document}

\maketitle

\begin{abstract}

Feed-forward 3D reconstruction models have made rapid progress in
camera pose estimation, depth prediction, and scene reconstruction, yet their
robustness to degradations encountered during real-world capture remains unclear. 
A key obstacle is that paired clean and degraded views with reliable 3D ground
truth are difficult to collect, making the effects of such degradations on models hard to quantify.
To this end, we introduce Degrade3D, a degradation-robustness benchmark for feed-forward 3D reconstruction models.
Built on standard 3D evaluation datasets (ScanNet++, Replica, and HM3D), Degrade3D leverages
their ground-truth meshes to render paired clean and degraded views through a physically based ray-tracing pipeline.
We evaluate feed-forward models on pose, depth, and reconstruction and uncover substantial
performance drops for all tested models, with the magnitude of these drops varying by task and degradation type.
Controlled mixed-view experiments further reveal that, unlike distractor views from
other scenes, degraded views can still provide useful geometric evidence.
We also find that confidence scores become increasingly unreliable indicators of
prediction error as degradation severity increases.
Finally, we explore ways to enhance corruption robustness and find that using image
restoration as preprocessing often worsens downstream 3D performance despite improving image quality.
We hope that Degrade3D and its findings will stimulate future research toward
developing more robust feed-forward 3D reconstruction models.

\end{abstract}

\begin{links}
    \link{Code}{https://github.com/123456seven89/Degrade3D}
\end{links}

\section{Introduction}

\begin{figure}[!t]
\centering
\includegraphics[width=\columnwidth]{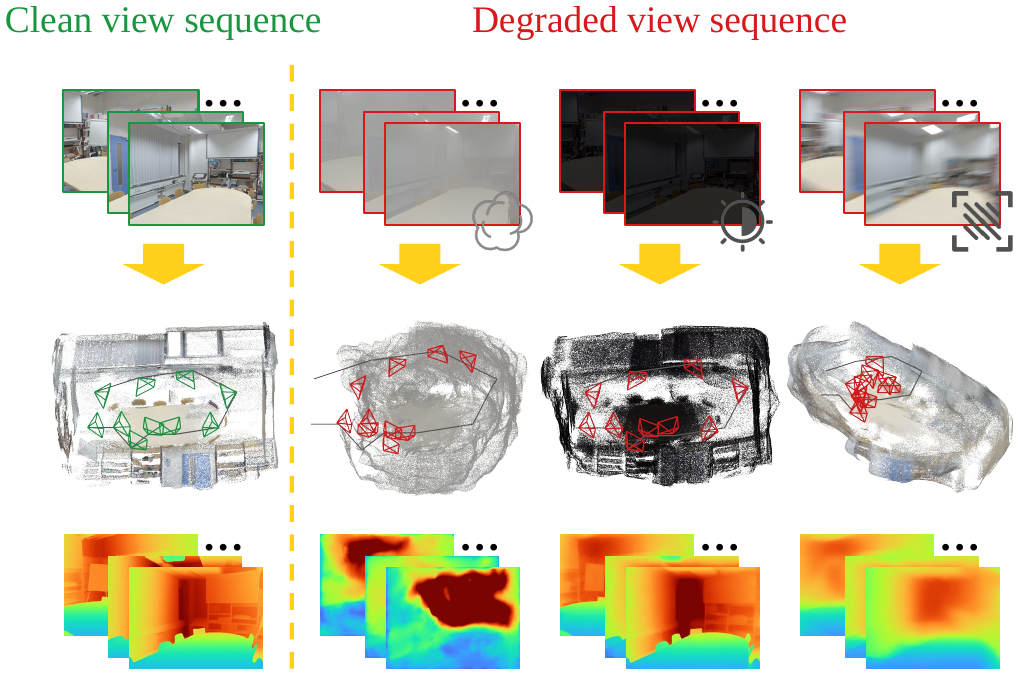}
\caption{A clean view sequence (left) lets a feed-forward model recover
accurate camera poses, depth, and point clouds. Degrading the same sequence
by fog, low light, or motion blur (right, one column each) makes the
predictions of the same model visibly worse, from noisy point clouds and
displaced cameras to a loss of the overall room structure.}
\label{fig:teaser}
\end{figure}

Feed-forward 3D models are reshaping multi-view perception. Unlike classical
geometry-based pipelines, which recover camera parameters and scene structure
through explicit cross-view feature matching and iterative geometric
optimization, feed-forward 3D models directly infer these quantities from unposed images. 
As these models move into robotics and embodied agents, they will increasingly
process real-world observations affected by defocus blur, motion blur, fog, low
light, overexposure, sensor noise, and compression artifacts. Such inputs differ
substantially from the clean, curated data used for training and evaluation.
These degradations can substantially impair camera pose estimation, depth
prediction, and scene reconstruction (Fig.~\ref{fig:teaser}), yet their
impact on feed-forward 3D models remains poorly understood.

Evaluating this robustness requires degradations that are both scalable and physically realistic. 
Real-world capture offers high physical fidelity, but obtaining
paired degraded and clean views with accurate 3D ground truth is extremely difficult. 
Synthetic alternatives are more scalable: corruptions synthesized without
geometry~\citep{imagenetc} or guided by a depth map~\citep{kar20223d} enable
standardized evaluation, but they modify an already formed image rather than
simulating image formation under the degraded condition.

We present Degrade3D, a controllable benchmark for evaluating the robustness
of feed-forward 3D models to common image degradations. 
Degrade3D builds on standard 3D evaluation datasets and uses their ground-truth
meshes to render views degraded by fog, defocus, motion blur, and extreme lighting
through physically based ray tracing in Blender; sensor noise and JPEG compression
are added directly in the image. 
It covers 30 indoor scenes, ten from each of ScanNet++, Replica, and HM3D, and
41 imaging conditions per scene: eight degradation types at five severity levels
plus a clean reference. The pipeline can be extended to more 3D datasets with ground-truth meshes. 
We then benchmark twelve feed-forward models alongside DUSt3R and MASt3R, two
representative optimization-based baselines. 
Our analysis spans four dimensions: (1) task robustness across camera pose,
depth, and reconstruction, and how it relates to clean capability; (2) view
composition, asking whether degraded views help or hurt when mixed with clean
ones; (3) the reliability of predicted confidence under degradation; and (4)
robustness enhancement through image restoration as preprocessing, model scale,
and degradation-specific fine-tuning.

Our evaluation exposes a substantial robustness gap on all three tasks. Every
model degrades sharply: the highest pose AUC@5 falls from $0.988$ to $0.587$,
and the lowest depth and reconstruction errors grow about $5\times$ and
$6\times$.
Recent progress has not closed this gap: degraded performance closely
tracks clean performance (Spearman $\rho \geq 0.82$ on all three tasks), so
gains under degradation mostly follow clean capability rather than robustness
beyond it.
Input composition matters as well: whereas mixing irrelevant distractor images
into the input harms prediction~\citep{robustvggt}, mixing in degraded views of
the same scene improves it.
Confidence scores also provide an unreliable signal: under degradation, they
become a markedly weaker guide to which predictions are inaccurate.
Image restoration does not provide a reliable remedy: among the conditions whose
image quality improves, $74\%$ reduce pose accuracy and $85\%$ increase depth error.
Model scaling improves performance under degradation without consistently narrowing
the clean-to-degraded gap.
Fine-tuning is effective: fine-tuning a model on our rendered degradations improves
its performance on the corresponding real-world degradations.
These results indicate that degradation robustness is a distinct and largely
unsolved failure mode of current feed-forward 3D models.

\section{Related Work}

\paragraph{Corruption robustness benchmarks.}
ImageNet-C~\citep{imagenetc} introduced the protocol that corruption robustness
studies still follow: a fixed set of corruption types is synthesized at graded
severity levels, released models are evaluated without training on them, and
performance under corruption is summarized by a corruption error normalized by
that of a reference model. The protocol has since been extended beyond
single-image classification to monocular depth~\citep{kong2023robodepth}, LiDAR
perception~\citep{robo3d}, and stereo and flow estimation, where
RobustSpring~\citep{oei2025robustspring} applies corruptions in a time-, stereo-, and
depth-consistent manner. RCP-Bench~\citep{rcpbench} further studies mixtures of
clean and corrupted information sources in collaborative perception.
Corruption generation has also moved closer to the physical
world: 3DCC~\citep{kar20223d} modifies real images using 3D information and shows
that the resulting corruptions expose failure modes different from their 2D
counterparts, and RealX3D~\citep{realx3d} avoids synthesis altogether by
capturing real scenes under blur, illumination changes, smoke, reflection, and
dynamic occlusion together with dense laser-scan geometry, and evaluates
feed-forward models on pose, depth, and reconstruction. Physical fidelity and
controllability trade off across these designs: real capture bounds which
conditions and how many scene--condition pairs can be recorded, whereas
image-space synthesis varies them freely without reproducing image formation.
Degrade3D renders paired clean and degraded views from ground-truth meshes, so
every scene is observed under every degradation type and severity while the
camera trajectory and the 3D ground truth stay fixed.

\paragraph{Feed-forward 3D reconstruction.}
DUSt3R~\citep{dust3r} casts two-view reconstruction as direct pointmap
regression from unposed, uncalibrated images, and later models extend this idea
to dense feature matching~\citep{mast3r}, streaming and recurrent
inference~\citep{cut3r}, joint prediction of pose, depth, and point maps for
unordered image sets~\citep{vggt,wang2025pi,da3,mapanything,fast3r,mvdust3r}, faster
inference for many views~\citep{selffastvggt}, and model and data
scaling~\citep{vggtomega}. Unlike classical pipelines, these models lack
explicit geometric verification and outlier rejection, so their behavior under
unreliable inputs is unclear. Most instead predict heuristic per-pixel
confidence scores for filtering unreliable points, but these scores lack a
probabilistic interpretation~\citep{trust3r}; whether such a score ranks errors
correctly is normally assessed by sparsification and selective
prediction~\citep{ilg2018,poggi2020,geifman2017}. At the view level,
RobustVGGT~\citep{robustvggt} shows that unfiltered irrelevant images contaminate
the reconstruction, and identifies and removes them using signals in VGGT's
internal representations. Degraded views pose a different problem, since they
still observe the target scene. A common input-side strategy is image
restoration~\citep{restormer,adair}, and task-oriented variants optimize for
downstream recognition~\citep{unirestore}, but neither is evaluated on
multi-view geometry.

\section{The Degrade3D Benchmark}
\label{sec:benchmark}

\begin{figure*}[!t]
\centering
\includegraphics[width=\textwidth]{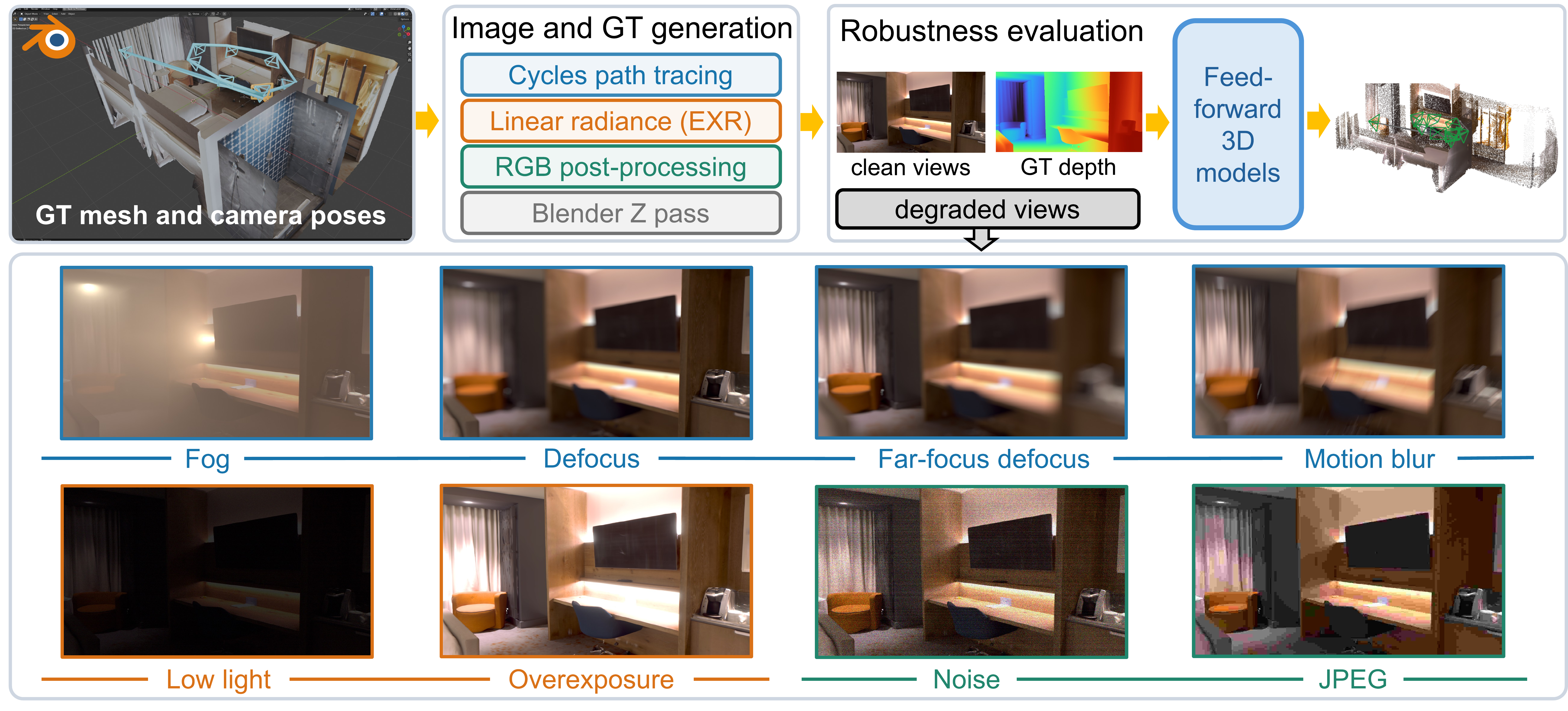}
\caption{Overview of Degrade3D. Ground-truth meshes and fixed camera poses yield
paired clean and degraded views through Cycles path tracing (fog, defocus,
far-focus defocus, motion blur), linear-radiance processing (low light,
overexposure), or RGB post-processing (noise, JPEG); colors link each path to its
degradations and Blender's Z pass supplies shared depth ground truth. Models
receive only RGB views.}
\label{fig:overview}
\end{figure*}

Degrade3D evaluates feed-forward 3D models under degradations that are \emph{controllable}, \emph{physically grounded}, and \emph{multi-view consistent}. We render degraded views from ground-truth meshes with fixed camera trajectories, so every corrupted observation is paired with a clean view at the same nominal camera pose and is evaluated against the original annotations at that nominal pose (Fig.~\ref{fig:overview}).

\subsection{Degradation Types}
\label{sec:pipeline}

Degrade3D combines physically rendered image-formation degradations, physics-motivated processing in linear radiance, and standardized corruptions applied after image formation. Given a scene mesh and a camera trajectory, \emph{fog}, \emph{defocus}, \emph{far-focus defocus}, and \emph{motion blur} are rendered with Blender's Cycles path tracer; \emph{low light} and \emph{overexposure} operate on the $32$-bit linear radiance before $8$-bit quantization; \emph{noise} and \emph{JPEG} are applied to the resulting $8$-bit image.

\textbf{1) Fog.}
Airborne droplets scatter light along every camera ray. We fill the scene with a participating medium whose density follows a 3D noise texture and path-trace it with multiple scattering, so contrast falls with the optical path length to each surface and emissive regions acquire halos; the medium density sets severity.

\textbf{2) Defocus.}
A real lens brings only one depth plane into focus. We render through a thin lens of finite aperture and focus each frame on the near field (the fifth percentile of ground-truth depth over the central $80\%$ of the frame, clamped to $0.6$--$1.8$\,m), so blur grows with depth offset instead of following a global kernel width, and the f-number sets severity.

\textbf{3) Far-focus defocus.}
The same optics focused on the far field instead, at the ninety-fifth percentile of depth over the central $60\%$ and clamped to $5.5$--$11$\,m: nearby structures blur while the far field stays sharp, the opposite failure pattern.

\textbf{4) Motion blur.}
A camera that moves during the exposure integrates radiance along its path. We keyframe a seeded camera perturbation about each nominal pose and let Cycles integrate over a shutter fixed at half a frame, so the mid-shutter pose remains the clean view and trails appear without viewpoint drift; the distance and angle swept during the exposure set severity.

\textbf{5) Low light.}
Reduced exposure lowers the photon count and makes sensor noise prominent. We scale the linear radiance down and apply a physics-motivated
Poisson--Gaussian sensor model~\citep{wei2020physics} that includes shot noise
on a full-well photoelectron budget, read noise, per-row banding, digital
gain, and $12$-bit quantization. The darkest regions therefore lose the
most signal, as in high-ISO imaging. The exposure shift and the noise
scales set severity.

\textbf{6) Overexposure.}
Excess radiance saturates the sensor and scatters inside the lens~\citep{spencer1995physically}. We scale the linear radiance up and let the energy above saturation drive local spill around saturated pixels, multi-scale veiling glare, and progressive highlight desaturation; operating on HDR input preserves the overflow energy that 8-bit clipping destroys, and the exposure shift sets severity.

\textbf{7) Noise.}
Sensors add noise even at nominal exposure. We apply the shot, read, and row-banding terms of the same Poisson--Gaussian model~\citep{foi2008practical} to the $8$-bit image, which keeps the signal-dependent, row-correlated statistics but does not simulate raw sensor readout; the photon budget sets severity.

\textbf{8) JPEG.}
Lossy storage and transmission. Each frame takes a low-bitrate encode--decode round trip with 4:2:0 chroma subsampling, following the digital-corruption convention of~\citet{imagenetc}; severity lowers the quality factor and additionally downscales before encoding at the highest levels to model bandwidth-limited channels. Like noise, JPEG acts after image formation and is independent of scene geometry.

Each type has five severity levels whose control parameters vary monotonically; the most extreme apertures are deliberate stress tests rather than physically realizable lenses. Together with the clean condition this yields $41$ imaging conditions per scene. Supplementary Table~S2 (Sec.~A.4) lists the full severity schedules.

\subsection{Benchmark Establishment}
\label{sec:establishment}

Degrade3D is built on three standard indoor 3D datasets: Replica~\citep{straub2019replica}, ScanNet++~\citep{yeshwanth2023scannet++}, and HM3D~\citep{ramakrishnan2021habitat}. We select ten scenes from each dataset. For every scene, we render an ordered $10$-view sequence at $1024 \times 768$ with a $60^{\circ}$ horizontal field of view along a fixed camera trajectory. Each view includes ground-truth depth, camera intrinsics, and camera pose; for reconstruction evaluation, the reference point cloud of each scene is obtained by back-projecting the ground-truth depth of all views.

In total, Degrade3D contains $30 \times 41 \times 10 = 12{,}300$ images, or $1{,}230$ scene--condition pairs evaluated per model and task. All three datasets use the same camera and output protocol and the same degradation pipeline, and all are included in the main evaluation; additional analyses use ScanNet++ unless stated otherwise.

\subsection{Evaluation Metrics}
\label{sec:metrics}

\paragraph{Task metrics.}
We report pose AUC@$5$ over all $45$ view pairs, thresholding the larger of the
relative rotation and translation-direction errors~\citep{posediffusion}; depth
AbsRel after per-scene median scale alignment~\citep{eigen2014depth,zhou2017}; and
reconstruction Overall, the mean of accuracy and completeness after Umeyama
alignment and ICP~\citep{dust3r,cut3r,wang2025pi}.

\paragraph{Corruption metrics.}
Let $E^{m}_{c,s}$ be model $m$'s error under degradation $c$ at severity $s$
and $E^{m}_{0}$ its clean error; we take $E=1-\mathrm{AUC@5}$ for pose and the
reported error directly for depth and reconstruction. Following the relative
corruption error of ImageNet-C~\citep{imagenetc}, we report
\begin{equation}
\mathrm{RmCE}^{m}=\frac{100}{N}\sum_{c=1}^{N}
\frac{\sum_{s=1}^{5}(E^{m}_{c,s}-E^{m}_{0})}
{\sum_{s=1}^{5}(E^{b}_{c,s}-E^{b}_{0})},
\label{eq:rmce}
\end{equation}
over the $N=8$ degradation types, taking VGGT as the reference model $b$.
Subtracting the clean error separates the loss caused by degradation from a
model's baseline capability; lower values are better and VGGT equals $100$.

\paragraph{Summary indicators.}
The main table reports clean performance, the mean over $40$ degraded
conditions, and RmCE. We provide mCE, Retention (analogous to the resilience
rate of~\citet{kong2023robodepth}), and effective robustness~\citep{taori2020measuring} in
the supplement. All benchmark comparisons are zero-shot using released
checkpoints; Sec.~\ref{sec:enhance} separately studies adaptation.

\section{Experiments}
\label{sec:experiments}

\subsection{Benchmark Configuration}
\label{sec:configuration}

\paragraph{Models.}
We evaluate fourteen 3D reconstruction models. The twelve
feed-forward models are VGGT~\citep{vggt}, VGGT-$\Omega$~\citep{vggtomega},
FastVGGT~\citep{selffastvggt}, $\pi^3$~\citep{wang2025pi}, Depth
Anything 3 (DA3-Giant, DA3-Large, DA3-Base, and DA3-Small)~\citep{da3},
Fast3R~\citep{fast3r}, CUT3R~\citep{cut3r},
MV-DUSt3R+~\citep{mvdust3r}, and MapAnything~\citep{mapanything}.
We additionally include DUSt3R~\citep{dust3r} and
MASt3R~\citep{mast3r} as optimization-based baselines.
Both use test-time global alignment to fuse feed-forward pairwise reconstructions.
Table~\ref{tab:mainboard} reports ten feed-forward models and both
optimization-based baselines; DA3-Base and DA3-Small appear only in the
controlled scale analysis of Sec.~\ref{sec:enhance}.

\paragraph{Evaluation protocol.}  
To ensure a fair comparison, we use the authors' released implementations
and public checkpoints and follow the official preprocessing and inference
settings of each model. For every scene, all models are evaluated on the same
ordered ten-view sequences: one clean sequence and one sequence for every
corruption type at each of the five severity levels. We evaluate pose, depth,
and reconstruction using the metrics in Sec.~\ref{sec:metrics}.

\begin{table*}[t]
\centering
\small
\setlength{\tabcolsep}{3.45pt}
\newlength{\modelhdrwidth}
\settowidth{\modelhdrwidth}{DA3-Giant (Lin et al. 2025)}
\begin{tabular}{@{}l ccc ccc ccc@{}}
\toprule
& \multicolumn{3}{c}{\textbf{Pose (AUC@5$\uparrow$)}} & \multicolumn{3}{c}{\textbf{Depth (AbsRel$\downarrow$)}} & \multicolumn{3}{c}{\textbf{Reconstruction (Overall$\downarrow$, m)}} \\
\cmidrule(lr){2-4}\cmidrule(lr){5-7}\cmidrule(lr){8-10}
\multicolumn{1}{@{}l}{\makebox[\modelhdrwidth][c]{\textbf{Model}}} & \textbf{Clean} & \textbf{Degraded} & \textbf{RmCE$\downarrow$} & \textbf{Clean} & \textbf{Degraded} & \textbf{RmCE$\downarrow$} & \textbf{Clean} & \textbf{Degraded} & \textbf{RmCE$\downarrow$} \\
\midrule
DA3-Giant~\citep{da3} & \textbf{0.988} & \textbf{0.587} & 87.6 & \textbf{0.014} & 0.126 & 115.2 & \textbf{0.019} & 0.223 & 108.8 \\
VGGT-$\Omega$~\citep{vggtomega} & \underline{0.959} & \underline{0.548} & 84.5 & \underline{0.016} & \underline{0.124} & \underline{79.7} & \underline{0.022} & \underline{0.197} & \underline{68.8} \\
DA3-Large~\citep{da3} & 0.918 & 0.408 & 113.9 & 0.019 & 0.154 & 152.4 & 0.028 & 0.280 & 150.9 \\
VGGT~\citep{vggt} & 0.904 & 0.433 & 100.0 & 0.018 & 0.153 & 100.0 & 0.023 & 0.258 & 100.0 \\
$\pi^3$~\citep{wang2025pi} & 0.864 & 0.509 & \underline{72.8} & 0.020 & \textbf{0.102} & \textbf{62.8} & 0.028 & \textbf{0.175} & \textbf{57.8} \\
MASt3R$^{\dagger}$~\citep{mast3r} & 0.831 & 0.363 & 103.4 & 0.054 & 0.275 & 270.4 & 0.049 & 0.273 & 145.1 \\
DUSt3R$^{\dagger}$~\citep{dust3r} & 0.727 & 0.209 & 114.0 & 0.038 & 0.298 & 298.2 & 0.050 & 0.466 & 254.8 \\
MapAnything~\citep{mapanything} & 0.632 & 0.218 & 89.3 & 0.035 & 0.246 & 176.6 & 0.045 & 0.327 & 130.5 \\
FastVGGT~\citep{selffastvggt} & 0.627 & 0.312 & \textbf{66.5} & 0.022 & 0.154 & 97.8 & 0.034 & 0.267 & 99.2 \\
MVDUSt3R+~\citep{mvdust3r} & 0.620 & 0.190 & 93.5 & 0.124 & 0.287 & 172.1 & 0.067 & 0.386 & 188.6 \\
CUT3R~\citep{cut3r} & 0.563 & 0.158 & 89.6 & 0.040 & 0.381 & 341.0 & 0.059 & 0.440 & 231.0 \\
Fast3R~\citep{fast3r} & 0.400 & 0.063 & 75.5 & 0.126 & 0.288 & 177.3 & 0.082 & 0.508 & 267.1 \\
\bottomrule
\end{tabular}
\caption{Main benchmark results. Degraded denotes the mean over $40$
conditions. RmCE follows Eq.~\ref{eq:rmce}, with VGGT $=100$; lower is
better. Best and second-best values are bold and underlined. AbsRel is capped
at $2.0$. $^{\dagger}$ denotes test-time global alignment.}
\label{tab:mainboard}
\end{table*}

\subsection{Corruption Robustness Analysis}
\label{sec:mainresults}

\begin{figure*}[!t]
\centering
\includegraphics[width=\textwidth]{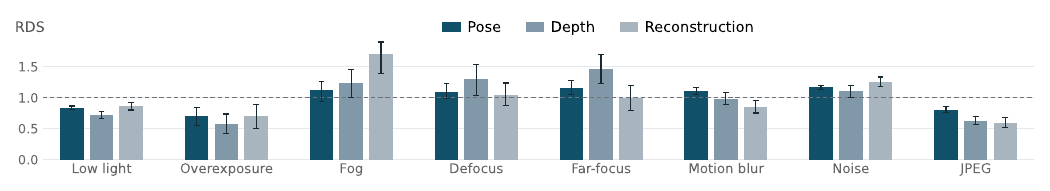}
\caption{Task-specific sensitivity to degradation types. Relative Degradation
Sensitivity (RDS) averages the clean-to-degraded drop over the twelve models and
five severity levels, normalized by the task-wise mean over the eight
degradation types; RDS $>1$ marks a larger-than-average drop for that task.}
\label{fig:rds}
\end{figure*}

\paragraph{Overall performance under degradation.}
All tested models suffer substantial performance drops on all three tasks
(Tab.~\ref{tab:mainboard}). Averaged over the $40$ degraded conditions
across all $30$ scenes, DA3-Giant achieves the highest pose AUC@5, yet its
score drops from $0.988$ to $0.587$. $\pi^3$ achieves the lowest depth and
reconstruction errors, but its depth error rises from $0.020$ to $0.102$
(approximately $5\times$), and its reconstruction error from $0.028$\,m to
$0.175$\,m (over $6\times$). Thus, even the strongest methods retain large
clean-to-degraded performance gaps, and no model leads on all three tasks.

\paragraph{Task-specific degradation effects.}
The relative impact of image degradations varies across the three tasks
(Fig.~\ref{fig:rds}). Relative to the task-wise average, fog has the largest
effect on reconstruction (RDS $1.71$), whereas far-focus defocus has the
largest effect on depth (RDS $1.47$). Pose exhibits a flatter sensitivity
profile, with noise, far-focus defocus, and fog producing the largest effects
(RDS $1.17$, $1.16$, and $1.12$, respectively). In contrast, overexposure
and JPEG have below-average effects on all three tasks. These results show
that the degradation types most challenging for one task are not necessarily
the most challenging for the others, motivating joint evaluation of pose,
depth, and reconstruction.

\paragraph{Clean performance and relative robustness.}
Performance on clean and degraded inputs is strongly correlated across
models, with Spearman's $\rho$ values of $0.94$, $0.82$, and $0.89$ for
pose, depth, and reconstruction, respectively. RmCE reveals different
patterns after discounting clean error: $\pi^3$ achieves the lowest RmCE for
depth ($62.8$) and reconstruction ($57.8$), whereas FastVGGT obtains the
lowest value for pose ($66.5$) despite weaker absolute pose performance.
Following the effective robustness analysis of~\citet{taori2020measuring}, regressions
on clean performance account for $88\%$, $61\%$, and $74\%$ of the variance
in degraded performance for the three tasks. Thus, degraded performance
largely tracks clean capability, while relative robustness can still differ
substantially among models.
See Supplementary Secs.~H.1--H.2 for additional scene evaluations and synthetic outdoor renders.

\subsection{Mixed Clean and Degraded Views}
\label{sec:mixedviews}

Inspired by RobustVGGT~\citep{robustvggt}, which shows that irrelevant images
inserted into the input disrupt feed-forward reconstruction, we ask whether
degraded views of the target scene behave the same way. A real capture often
contains a few such frames: motion blur from fast camera movement, defocus from
a missed focus, sensor noise, or JPEG artifacts from storage. They still observe
the target scene and thus widen its coverage, yet their image evidence is
unreliable. For each scene we sample twenty evenly spaced frames, keep ten clean
views as fixed anchors, and progressively insert $k$ of the remaining ten. The
inserted views are clean, degraded views of the same scene, or distractors
sampled from other scenes. We use the five degradation types that vary from
frame to frame, namely defocus, motion blur, overexposure, noise, and JPEG,
rather than conditions that persist over a capture, such as fog or low light.
All five are inserted at severity $1$: over the $500$ inserted--clean pairs the
mean PSNR is $20.8$\,dB and the mean SSIM is $0.69$. Pose and depth are always
evaluated on the ten anchors, so the inserted views act only as context. We
report VGGT, VGGT-$\Omega$, FastVGGT, and DA3-Giant on ten ScanNet++ scenes,
the four models for which we ran every arm.

\begin{figure}[!t]
\centering
\includegraphics[width=\columnwidth]{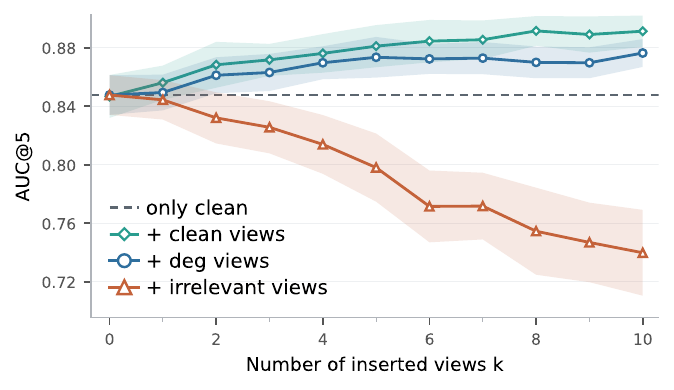}
\caption{Pose AUC@5 versus the number of inserted views $k$, evaluated on the ten
clean anchors only; the dashed line marks the anchors alone. Curves average four
models over ten scenes, the degraded curve also five degradation types at
severity $1$; shading is $\pm$one standard error across scenes.}
\label{fig:mixedviews}
\end{figure}

\paragraph{Same-scene degraded views differ from distractors.}
Inserting ten degraded views raises mean pose AUC@5 from $0.848$ to $0.876$ (Fig.~\ref{fig:mixedviews}),
about two thirds of the $+0.043$ obtained by inserting the same views clean,
whereas ten cross-scene distractors lower it to $0.740$ and no scene improves,
consistent with the sensitivity to distractor views reported
by~\citet{robustvggt}. For depth, ten degraded views
leave mean AbsRel unchanged ($0.0176$ to $0.0176$), clean views reduce it to
$0.0153$, and distractors raise it to $0.0229$. A degraded view still observes
the target scene, so its wider coverage offsets its lower image quality, whereas
an irrelevant view can only inject spurious correspondences.
The pose gain is nonetheless model- and dose-dependent: at $k=10$ it ranges from
$+0.008$ for DA3-Giant, which already reaches $0.972$ on clean input and
saturates after one inserted view, to $+0.056$ for FastVGGT, and it keeps
growing with $k$ for VGGT ($+0.008$ at $k=1$, $+0.032$ at $k=10$). Extending the
degraded arm to four further models brings the mean over all eight to $+0.002$,
with three of them declining by up to $0.049$. Same-scene degraded views are
therefore not universally beneficial, but they retain geometric value that
irrelevant views lack.

\subsection{Confidence Reliability under Degradation}
\label{sec:confidence}

We examine whether each model's dense confidence scores remain informative
about per-pixel depth error under degradation. With higher scores indicating
more reliable predictions, we progressively remove pixels from lowest to
highest confidence and measure AbsRel on the remaining predictions, the
standard sparsification protocol; an oracle instead removes pixels in
descending order of their true depth error~\citep{ilg2018,poggi2020,trust3r}. To compare severity levels
without conflating ranking quality with overall error magnitude, we divide the
confidence-ranked, oracle, and random curves for each image by its
full-coverage AbsRel. We report the resulting normalized AUSE (shown as AUSE
in Tab.~\ref{tab:confidence}), the area between the confidence-ranked and
oracle curves; AURG, the gain over random sparsification; and Spearman's
$\rho$ between confidence and negative per-pixel error. Metrics are computed
per image after the per-scene median scale alignment of our depth protocol,
then averaged over views, scenes, and degradation types.

\begin{table*}[t]
\centering
\footnotesize
\setlength{\tabcolsep}{1.5pt}
\ifdefined\confmodelhdrwidth\else\newlength{\confmodelhdrwidth}\fi
\settowidth{\confmodelhdrwidth}{DA3-Giant (Lin et al. 2025)}
\begin{tabular*}{\textwidth}{@{\extracolsep{\fill}}l rrrr rrrr rrrr@{}}
\toprule
& \multicolumn{4}{c}{\textbf{AUSE$\downarrow$}}
& \multicolumn{4}{c}{\textbf{AURG$\uparrow$}}
& \multicolumn{4}{c}{\textbf{$\rho\uparrow$}} \\
\cmidrule(lr){2-5}\cmidrule(lr){6-9}\cmidrule(lr){10-13}
\multicolumn{1}{@{}l}{\makebox[\confmodelhdrwidth][c]{\textbf{Model}}}
& \multicolumn{1}{c}{\textbf{Clean}} & \multicolumn{1}{c}{\textbf{Sev.~1}} & \multicolumn{1}{c}{\textbf{Sev.~3}} & \multicolumn{1}{c}{\textbf{Sev.~5}}
& \multicolumn{1}{c}{\textbf{Clean}} & \multicolumn{1}{c}{\textbf{Sev.~1}} & \multicolumn{1}{c}{\textbf{Sev.~3}} & \multicolumn{1}{c}{\textbf{Sev.~5}}
& \multicolumn{1}{c}{\textbf{Clean}} & \multicolumn{1}{c}{\textbf{Sev.~1}} & \multicolumn{1}{c}{\textbf{Sev.~3}} & \multicolumn{1}{c}{\textbf{Sev.~5}} \\
\midrule
DA3-Giant~\citep{da3} & 0.284 & \textbf{0.276} & \underline{0.379} & 0.574 & \underline{0.425} & \textbf{0.413} & \underline{0.229} & -0.011 & 0.281 & \textbf{0.332} & \textbf{0.220} & 0.010 \\
VGGT-$\Omega$~\citep{vggtomega} & \underline{0.244} & \underline{0.289} & 0.384 & 0.525 & \textbf{0.426} & \underline{0.348} & 0.224 & 0.040 & \underline{0.332} & 0.259 & 0.166 & 0.031 \\
DA3-Large~\citep{da3} & 0.248 & 0.337 & 0.436 & 0.596 & 0.423 & 0.302 & 0.149 & -0.040 & \textbf{0.341} & \underline{0.269} & 0.168 & -0.022 \\
VGGT~\citep{vggt} & 0.467 & 0.473 & 0.478 & 0.580 & 0.162 & 0.127 & 0.098 & -0.030 & -0.007 & 0.038 & 0.102 & 0.022 \\
$\pi^3$~\citep{wang2025pi} & 0.269 & 0.324 & \textbf{0.353} & 0.446 & 0.390 & 0.297 & \textbf{0.241} & 0.115 & 0.244 & 0.209 & \underline{0.193} & \textbf{0.107} \\
MASt3R$^{\dagger}$~\citep{mast3r} & 0.394 & 0.451 & 0.562 & 0.674 & 0.211 & 0.167 & 0.021 & -0.127 & 0.038 & 0.062 & 0.007 & -0.072 \\
DUSt3R$^{\dagger}$~\citep{dust3r} & 0.279 & 0.326 & 0.395 & \textbf{0.427} & 0.347 & 0.261 & 0.146 & \underline{0.118} & 0.233 & 0.203 & 0.128 & \underline{0.078} \\
MapAnything~\citep{mapanything} & 0.460 & 0.496 & 0.524 & 0.666 & 0.150 & 0.096 & 0.025 & -0.096 & 0.035 & 0.052 & 0.032 & -0.006 \\
FastVGGT~\citep{selffastvggt} & 0.493 & 0.484 & 0.480 & 0.592 & 0.116 & 0.109 & 0.091 & -0.039 & 0.002 & 0.030 & 0.101 & 0.008 \\
MVDUSt3R+~\citep{mvdust3r} & 0.496 & 0.499 & 0.538 & 0.521 & 0.167 & 0.132 & 0.035 & 0.033 & 0.103 & 0.128 & 0.036 & 0.027 \\
CUT3R~\citep{cut3r} & 0.365 & 0.403 & 0.484 & 0.512 & 0.260 & 0.160 & 0.036 & -0.007 & 0.194 & 0.132 & 0.008 & -0.034 \\
Fast3R~\citep{fast3r} & \textbf{0.231} & 0.328 & 0.423 & \underline{0.429} & 0.122 & 0.133 & 0.105 & \textbf{0.136} & 0.089 & 0.115 & 0.081 & 0.074 \\
\bottomrule
\end{tabular*}
\caption{Confidence--error alignment on ScanNet++. AUSE and AURG use per-image
sparsification curves normalized by full-coverage AbsRel; each severity averages
eight degradation types and ten scenes. Lower AUSE and higher AURG/$\rho$ are
better, and negative AURG denotes worse-than-random rejection. Best and
second-best values are bold and underlined; $^{\dagger}$ marks test-time global
alignment.}
\label{tab:confidence}
\end{table*}

\paragraph{Confidence scores become less informative as degradation intensifies.}
Table~\ref{tab:confidence} reveals a systematic loss of error-ranking
ability as degradation becomes more severe. Averaged over the twelve
models, normalized AUSE increases from $0.352$ on clean inputs to
$0.391$, $0.453$, and $0.545$ at severity levels $1$, $3$, and $5$,
respectively. Over the same range, AURG decreases from $0.267$ to
$0.008$, while Spearman's $\rho$ falls from $0.157$ to $0.019$.
Every model exhibits a higher AUSE at severity $5$ than on clean
inputs, while AURG and $\rho$ decrease for $11$ and $10$ of the
$12$ models, respectively. Moreover, seven models have negative
AURG at severity $5$, meaning that rejecting pixels according to
their predicted confidence is, on average, less effective than
random rejection. Because AUSE and AURG are normalized per image
and $\rho$ is rank-based, this deterioration cannot be explained
solely by the increase in overall depth error.

\begin{figure}[!t]
\centering
\includegraphics[width=\columnwidth]{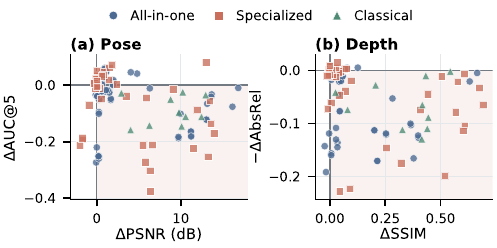}
\caption{Each point is one preprocessing configuration, degradation type, and
severity on ten ScanNet++ scenes, with 3D deltas averaged over four models
($n{=}105$) relative to the same degraded views without preprocessing. Upward is
better; shading marks improved image quality but degraded 3D performance.}
\label{fig:restoration}
\end{figure}

\subsection{Robustness Enhancement}
\label{sec:enhance}

\paragraph{Image Restoration as Preprocessing.}
\label{sec:restoration}

A natural test-time strategy is to restore degraded views before passing them
to a frozen 3D model. We evaluate ten off-the-shelf preprocessing
configurations spanning all-in-one restoration~\citep{adair,unirestore},
degradation-specific restoration~\citep{restormer,adarevd,aprrd,hvicidnet,bilalora},
and classical preprocessing (adaptive gamma correction and BM3D~\citep{bm3d})
on ten ScanNet++ scenes, and test the resulting views with VGGT, DA3-Large,
$\pi^3$, and VGGT-$\Omega$. Because the all-in-one restorers do not improve
image quality uniformly across Degrade3D, we evaluate each only on degradation
types for which its mean $\Delta$PSNR over the five severity levels is
positive. This selection uses image quality alone and no 3D outcome.
Specialized and classical configurations are evaluated on their predefined
matched types.

Improvements in image quality often fail to transfer to 3D predictions
(Fig.~\ref{fig:restoration}). Of the 91 conditions with increased PSNR, 67
($74\%$) reduce pose AUC@5. Likewise, 80 of the 94 conditions with increased
SSIM ($85\%$) increase depth AbsRel. The mismatch also extends to
reconstruction: 70 of the 91 PSNR-improving conditions and 73 of the 94
SSIM-improving conditions increase Overall error. Some conditions improve both
image and 3D metrics, so restoration is not uniformly harmful. Nevertheless,
the failures are not isolated: among PSNR-improving conditions, median pose
AUC@5 decreases by $0.039$ and reconstruction Overall increases by $0.040$~m;
among SSIM-improving conditions, median depth AbsRel increases by $0.021$.
Improvements in PSNR or SSIM alone are therefore not reliable evidence of
geometric benefit.
This mismatch echoes prior observations that denoising can reduce corruption
robustness~\citep{imagenetc} and work distinguishing image fidelity from
downstream utility~\citep{unirestore}; our results show that it also arises in
multi-view pose, depth, and reconstruction.

\begin{table}[!t]
\centering
\footnotesize
\setlength{\tabcolsep}{1.8pt}
\renewcommand{\arraystretch}{1.16}
\begin{tabular*}{\linewidth}{@{\extracolsep{\fill}}l cc cc cc@{}}
\toprule
& \multicolumn{2}{c}{\textbf{Pose}}
& \multicolumn{2}{c}{\textbf{Depth}}
& \multicolumn{2}{c}{\textbf{Recon.}} \\
\cmidrule(lr){2-3}\cmidrule(lr){4-5}\cmidrule(lr){6-7}
\textbf{Model}
& \textbf{Deg.$\uparrow$} & \textbf{RmCE$_{\mathrm{B}}\downarrow$}
& \textbf{Deg.$\downarrow$} & \textbf{RmCE$_{\mathrm{B}}\downarrow$}
& \textbf{Deg.$\downarrow$} & \textbf{RmCE$_{\mathrm{B}}\downarrow$} \\
\midrule
Small & 0.110 & \textbf{81.4} & 0.214 & 101.3 & 0.350 & 103.8 \\
Base  & 0.200 & 100.0 & 0.198 & 100.0 & 0.327 & 100.0 \\
Large & \underline{0.356} & 112.0 & \underline{0.167} & \underline{87.6}
      & \underline{0.278} & \underline{86.2} \\
Giant & \textbf{0.519} & \underline{95.0} & \textbf{0.138} & \textbf{71.6}
      & \textbf{0.220} & \textbf{71.8} \\
\bottomrule
\end{tabular*}
\caption{Effect of DA3 model scale. Degraded reports the mean over $40$
conditions for pose AUC@5, depth AbsRel, and reconstruction Overall (m).
RmCE$_{\mathrm{B}}$ uses DA3-Base as the reference ($=100$).}
\label{tab:da3_scaling}
\end{table}

\paragraph{Effect of Model Scale.}
Prior corruption benchmarks report mixed effects of model size: larger
classifiers can be more robust~\citep{imagenetc}, whereas larger depth models
need not be~\citep{kong2023robodepth}. We examine four released variants within the
DA3 family, from Small to Giant (Tab.~\ref{tab:da3_scaling}). Performance
under degradation improves consistently with model scale: pose AUC@5 increases
from $0.110$ to $0.519$, while depth AbsRel and reconstruction Overall decrease
from $0.214$ to $0.138$ and from $0.350$ to $0.220$~m, respectively. The
relative gains are task-dependent: RmCE$_{\mathrm{B}}$ decreases to $71.6$ for
depth and $71.8$ for reconstruction, but varies non-monotonically for pose.
Thus, larger variants perform better under degradation across all three tasks,
but do not uniformly reduce the clean-to-degraded gap.

\begin{figure}[!t]
\centering
\includegraphics[width=0.91\columnwidth]{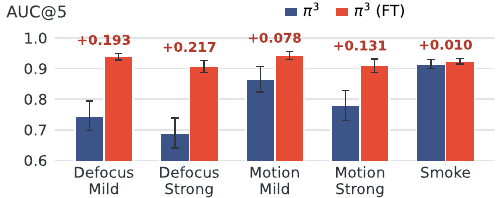}
\caption{Transfer to real RealX3D captures. Bars compare the released
$\pi^3$ with degradation-specific fine-tuned variants; red labels give AUC@5
gains. Error bars: $\pm1$ standard error over eight scenes; the $y$-axis is
truncated at $0.60$.}
\label{fig:fttransfer}
\end{figure}

\paragraph{Degradation-Specific Fine-Tuning.}
Synthetic degradations can also serve as data augmentation for
robustness~\citep{kar20223d,kong2023robodepth}. Do such gains transfer to real captures?
To a degree. We fine-tune a separate $\pi^3$ model on ScanNet++ views rendered
with defocus, motion blur, or fog and evaluate it on the corresponding condition
in the public RealX3D release~\citep{realx3d}. For each condition we train on
the rendered severity whose effect on the pretrained model matches that of the
real condition. The study therefore probes the fidelity of our rendered
degradations rather than held-out sim-to-real generalization.
Figure~\ref{fig:fttransfer} shows that pose AUC@5 rises from $0.746$ to $0.939$
under mild defocus and from $0.690$ to $0.907$ under strong defocus; under mild
and strong motion blur it rises from $0.866$ to $0.944$ and from $0.779$ to
$0.910$. The fine-tuned defocus and motion variants retain mean clean-input
AUC@5 of $0.951$ and $0.958$. Transfer is weaker between different phenomena:
training on rendered fog and testing on real smoke gives only
$0.915\!\rightarrow\!0.925$. Training on rendered defocus and motion blur
therefore helps on their real counterparts, supporting the fidelity of these
degradations, whereas rendered fog does not substitute for real smoke.
See Supplementary Sec.~H.3 for the joint fine-tuning results on Degrade3D.

\section{Conclusion}

We introduced Degrade3D, a controllable benchmark for corruption robustness in
feed-forward 3D reconstruction. Unlike real capture, which fixes the conditions
that can be recorded, and image-space synthesis, which does not reproduce image
formation, rendering from ground-truth meshes observes every scene under every
degradation type and severity with the camera trajectory and 3D ground truth
fixed. Benchmarking fourteen models shows that all degrade sharply, that the
degradations hardest for one task are not hardest for the others, and that
performance under degradation largely follows clean capability. The safeguards
these models carry hold up poorly: predicted confidence becomes a weaker guide to
error, and image restoration improves PSNR or SSIM while often harming geometry.
Scale and fine-tuning help only partly: fine-tuning transfers to real captures
within the condition it was trained on, at a rendered severity matched to that
condition rather than held out. Corruption robustness therefore remains an open
problem rather than a by-product of better clean performance, and extending
Degrade3D to outdoor scenes, compound degradations, and diverse capture devices
is an important next step toward models that stay dependable under imperfect
imagery.

\section*{Acknowledgments}

This work was supported in part by the Shandong Province Overseas Young Talents Program (2026HWYQ-009), National Natural Science Foundation of China (No. 62606289) and the Key Research and Development Program of Shandong Province, China (2025CXGC010901).

\bibliography{references}

\end{document}